\documentclass[conference]{IEEEtran}
\IEEEoverridecommandlockouts
\usepackage{times}
\usepackage{amsmath}
\usepackage{tikz}
\usepackage[numbers]{natbib}
\usepackage{multicol}
\usepackage{booktabs} 
\usepackage{graphicx}
\usepackage[export]{adjustbox}
\usepackage{duckuments}
\usepackage{subcaption}
\usepackage{xcolor}
\let\labelindent\relax
\usepackage{enumitem}
\usepackage{capt-of}  
\usepackage{etoolbox} 
\usepackage[bookmarks=true]{hyperref}
\newcommand{\calD}{\mathcal{D}}
\newcommand{\calS}{\mathcal{S}}
\newcommand{\calA}{\mathcal{A}}

\begin{document}

\title{Agentic Interactive Real-to-Sim for Robotic Manipulation}

\author{
    \IEEEauthorblockN{
        Jiaxin Yang$^{1,\dagger}$,
        Zofie Christian$^{1,\dagger}$,
        Pranay Thangeda$^{2}$,
        Wanxin Jin$^{3}$,
        Yifan Zhu$^{1,*}$
    }
    \IEEEauthorblockA{$^{1}$University of Illinois Chicago}
    \IEEEauthorblockA{$^{2}$University of Illinois Urbana-Champaign}
    \IEEEauthorblockA{$^{3}$Arizona State University}
    \thanks{$^{\dagger}$Equal contribution.}
    \thanks{$^{*}$Corresponding author.}
}
\IEEEaftertitletext{%
    \vspace{-0.8cm}
    \begin{center}
        \includegraphics[width=1\linewidth]{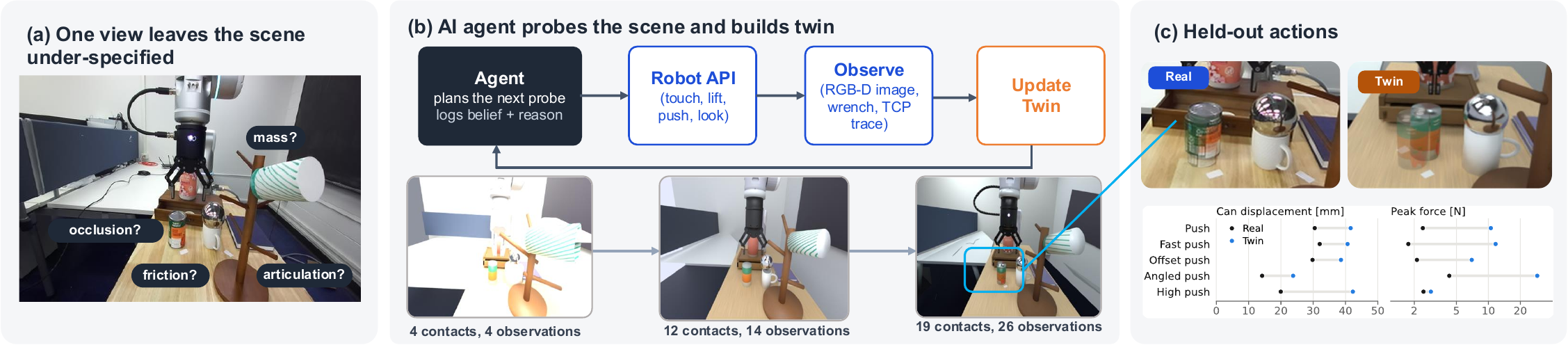}
        \captionof{figure}{\textbf{Agentic interactive real-to-sim.} (a)~One camera view leaves geometry, mass, friction, and joints unidentified. (b)~An AI agent probes the scene through a robot API, observes the results, and updates a simulated twin; bottom: the twin as probing proceeds. (c)~On held-out actions, the final twin matches the real scene visually but over-predicts displacement and peak force.}
        \label{fig:teaser}
    \end{center}
}

\maketitle

\begin{abstract}
Images and video alone often fail to provide enough information to be able to faithfully recover a scene in its entirety, as occlusions hide geometry, and physical parameters such as mass and friction cannot be identified without interaction. Traditional active-perception methods select informative actions by maximizing expected information gain, which is intractable for the high-dimensional parameters of a full simulation. In this work, we examine whether frontier AI agents, drawing on common-sense knowledge and 3D understanding, can instead plan and execute their own information-gathering interactions by controlling a robot manipulator and building a faithful simulated twin of the scene. We evaluate agents on both a dynamic sim-to-sim benchmark, Sim2SimBench, which generates fresh source worlds with hidden ground truth, and real-to-sim experiments on physical tabletop scenes using the same API. The scenes are created with intentional challenges to test the capabilities of frontier agents, with visual occlusions, complex textures and lighting, and diverse objects and physical parameters. Preliminary results suggest that while agents can substantially improve their estimates of geometry, mass, and appearance through interactions, they still struggle with friction, contact forces, and predicting motion under unseen actions.
\end{abstract}


\IEEEpeerreviewmaketitle

\section{Introduction}

Recovering a faithful simulation from real-world data, or real-to-sim, has essential applications in robotics, including policy training~\cite{torne2024rialto}, online model-predictive control~\cite{izadinia2020rmpc}, and policy evaluation~\cite{li2025simpler}.
Existing methods for real-to-sim often aim to recover simulations from images or videos~\cite{jiang2025phystwin,li2023pacnerf,torne2024rialto}, sometimes also incorporating robot state and force data~\cite{zhu2025oneshot}.
However, the problem can remain fundamentally under-specified as multiple simulations may explain the available observations equally well due to visual occlusions and insufficient data to identify physical parameters.

On the other hand, robotics has a long history of leveraging active robot interactions to collect informative data and reduce uncertainty about models of the environment~\cite{bohg2017interactive,hausman2015articulation,kruzliak2024interactive}.
We refer to the use of such interactions to recover a simulation as \emph{interactive real-to-sim}.
To reduce the cost of real-world information gathering in interactive real-to-sim, active-perception approaches select actions that maximize expected information gain~\cite{hausman2015articulation,kruzliak2024interactive}. However, evaluating information gain is computationally challenging, and existing work is limited to tractable problems and task-specific approximations, such as Gaussian process and Bayesian optimization for tactile shape exploration and physical parameter identification~\cite{matsubara2017tactile, zhu2018fast}, volumetric information-gain approximations for next-best-view planning~\cite{isler2016information}, and contact-aware Fisher-information maximization for active identification of small sets of physical or geometric parameters~\cite{sathyanarayan2025contact}.
Extending these techniques to general real-to-sim problems remains challenging, as the simulation parameters to be identified can be extremely high-dimensional, encompassing geometry, texture, ambient lighting, and physical properties.

Recently, agentic approaches based on frontier vision-language models (VLMs) have shown impressive capabilities in robot policy synthesis~\cite{liang2023code}, 3D understanding~\cite{marsili2025vadar}, and real-to-sim from videos~\cite{chen2026agentic}.
In this work, we aim to evaluate how well agents can perform interactive real-to-sim by directly controlling a robot manipulator to perform real-world information-gathering actions.
We hypothesize that, given their demonstrated capabilities in 3D understanding and real-to-sim from videos, together with their common-sense knowledge, agents can plan and execute their own information-gathering interactions without explicit information-gain evaluations, and use what they observe to build a simulation that is measurably more faithful to the real world than one built from passive observation alone.

We test this hypothesis in both simulation and the real world. Prior work has shown that static benchmarks are easy for large language models to memorize, which can skew results~\cite{balloccu-etal-2024-leak,deng-etal-2024-investigating,magar-schwartz-2022-data}. Dynamic benchmarks avoid this---a public generator produces fresh scenes on demand, so the evaluation scenes never exist ahead of time and cannot leak into training data~\cite{chen-etal-2025-benchmarking-large}. We therefore introduce Sim2SimBench, to our knowledge the first dynamic sim-to-sim benchmark for evaluating how faithfully agents can recover a simulation of a scene.

In summary, with this extended abstract, we aim to make two contributions:
\begin{enumerate}[leftmargin=*]
    \item Sim2SimBench: a dynamic benchmark for sim-to-sim evaluation, in which keyed source worlds are generated from a public generator so that agents can be tested on fresh, unseen scenes against hidden ground truth; and
    \item We execute a comprehensive evaluation of agentic performance in both real-to-sim and sim-to-sim contexts, measuring how well agents recover a simulated twin from interaction, and perform analysis on the agent strategies and behaviors in solving interactive real-to-sim.
\end{enumerate}

\section{Problem Formulation}

We ask an agent to identify a faithful simulation of an environment by controlling a robot in it to collect information through physical interaction and updating the simulation accordingly. The agent has access to the known robot model, calibrated RGB-D camera(s), and the robot control and sensing APIs, including the robot onboard force-torque sensor readings. At round $t$, let $\calD_t$ be the interaction history, including the robot actions and all sensor observations until $t$, and let $\hat{\calS}_t=(h_t,\theta_t)$ be the current scene model,
with discrete structure $h_t$ and continuous parameters $\theta_t$. T $h_t$ covers object instances, shape classes, light sources and articulation structure; $\theta_t$ covers their physical, shape, texture and lighting parameters. The agent chooses the next interaction as an active learning policy $\pi$ and updates the simulator as a model optimizer $U$: $a_t=\pi(\hat{\calS}_t,\calD_t)\in\calA_t,\,\hat{\calS}_{t+1}=U(\hat{\calS}_t,\calD_{t+1})$, where $\calA_t$ is the set of feasible actions, and $\calD_{t+1}$ includes new observations from executing $a_t$. Given a budget $B$ (e.g., number of physical interactions, contact-free moves, and camera readings, and total wall-clock time), the goal is to obtain a simulator that has accurate discrete and continuous parameters, which can faithfully predict robot manipulation outcomes in the scene, including states, interaction forces, and photorealistic renderings. 

\section{Methods}
\subsection{System Overview}

Our evaluation follows three design principles, applicable to both sim-to-sim and real-to-sim settings. First, we design scenes that evaluate the main failure cases of real-to-sim. This includes occlusion (blocked or hidden objects), complex geometries and materials (shiny surfaces, mesh material, glass, hard-to-grasp shapes), and articulations (pull-out drawers, hinged lids). Second, we design scenes that are free of data leakage to ensure fair assessment across all categories and methods. In both simulation and the real world, the agent can learn about the scene only through interacting with it. Third, the sim-to-sim and real-to-sim settings have the same API, action primitives, and similar budgets, allowing results to be comparable across agents and scenes.

The agent used for the experiments is OpenAI's GPT-6.2 Astra run at its highest reasoning level in the Codex command-line interface, with no harness or scaffolding. The prompt specifies the task, the API, and the submission format. It also gives three rules: First, every rendered pixel must be simulated and cannot be copied from observations. Second, every estimate that the agent provides must be labeled observed, inferred, or assumed, with reasons provided for assumptions. Third, the agent must log its beliefs and reasons before every action. The submission includes a runner, which the evaluator runs offline on unseen actions and views, and is frozen before any ground truth is released. The agent may use PhysX (Isaac Sim), MuJoCo/MJX, or Newton for physics and Blender/Cycles or Isaac Sim RTX for rendering. 

In sim-to-sim, the robot is a floating parallel-jaw gripper. In real-to-sim, it is a 7-DoF arm with a parallel-jaw gripper mounted on a tabletop. 
In both settings, the API returns calibrated RGB-D images (sim-to-sim has a fixed and a wrist camera; real-to-sim has a single fixed camera) and, for each executed motion, the robot's measured pose, gripper width and wrist wrench at 100\,Hz. Along with the twin, the agent must report each estimated physical parameter with an uncertainty interval and a status label, so that a twin can be judged on both accuracy and calibration.



\subsection{Dynamic Sim-to-Sim Benchmark} 


We build a dynamic benchmark~\cite{chen-etal-2025-benchmarking-large}: a public scene generator whose instances are drawn with a secret key, so that scenes stay hidden yet can be reproduced exactly by the keyholder.


\subsubsection{Scene generation} \label{sec:difficulty} The generator builds each scene, including objects, layout, physical parameters, materials and lighting, from a seed and the key, drawing physics and appearance from separate keyed streams. Scenes that fail physical checks (interpenetrating objects, unstable rest poses) or visual checks (objects lost in shadow) are redrawn (Fig.~\ref{fig:3}). Because every evaluation draws new scenes, we score each scene's difficulty from the generator's description, before any simulation, using six factors: clutter, hidden physical unknowns, prior width (how little an object's visible material constrains its mass), coupling (stacked or contained objects), articulation, and hidden state (e.g.\ container contents, hollow shells). Each factor is ranked as a percentile among 500 scenes drawn under a public key, and the difficulty is the mean rank, from 0 (easiest) to 1 (hardest).

\subsubsection{Interaction and submission} Agents interact with the source world only through a server API that budgets contact actions, free moves, resets and observations. They then submit a deterministic twin in any simulator, with a runner that replays actions, renders observations and reports parameter estimates with uncertainty.



  
\section{Evaluation}
\label{sec:evaluation}


\subsection{Insights to be gained}
We investigate several questions in our evaluation:
\begin{itemize}
    \item How well can the agent recover an accurate simulation?
    \item What strategies does the agent adopt to simulate the source world?
    \item What design choices help the agent perform better?
    \item How much are current agents' capabilities in real-to-sim restricted by the fidelity of the simulators and renderers?
\end{itemize}

\subsection{Metrics}
Given a twin, we evaluate it along three axes, each targeting a different failure mode: whether it behaves like
the source world under interaction (\texttt{prediction}), whether it looks like it (\texttt{appearance}), and whether its parameters are correct if the ground truth is available (\texttt{parameters}). In both settings, we also evaluate the no-interaction baseline, the agent's first twin, built from its initial observations and priors before any contact.



To measure \texttt{prediction}, we execute held-out actions the agent never saw (randomly sampled pushes and grasp-and-lifts) in both the source world and the twin. For every object that moved in the source world, we compare its displacement and rotation from its own start pose with its twin counterpart's, and report the median error over all (action, object) pairs in a scene. We also report the median over actions of the wrist-force RMSE, 
whether each action's outcome (completion or protective stop) matches, and the error on the agent's own replayed actions. On real hardware, we use the spread of repeated actions as a noise floor.
For \texttt{appearance}, we compare images of the source world with renders of the twin from the same calibrated camera, using PSNR, SSIM (grayscale) and RGB MAE (0--255). In both settings, we report these on the canonical view, the fixed camera's image of the scene before any interaction; in simulation, the agent may also fit appearance to wrist-camera views, so we additionally report them on views it captured but held out of fitting.
For \texttt{parameters}, whenever the twin reports a parameter with a ground-truth counterpart, we report the MAE, whether the ground truth falls inside the agent's claimed uncertainty interval, and whether its status label (observed, inferred, assumed, or unidentified) is accurate. On real hardware, geometry, friction, and center of mass have no easily measured ground truth, so we evaluate only mass, measured on a scale, and object dimensions, measured with calipers or tape.

\subsection{Sim-to-Sim Results}
\begin{figure*}[!t]
    \centering
    \includegraphics[width=0.95\textwidth]{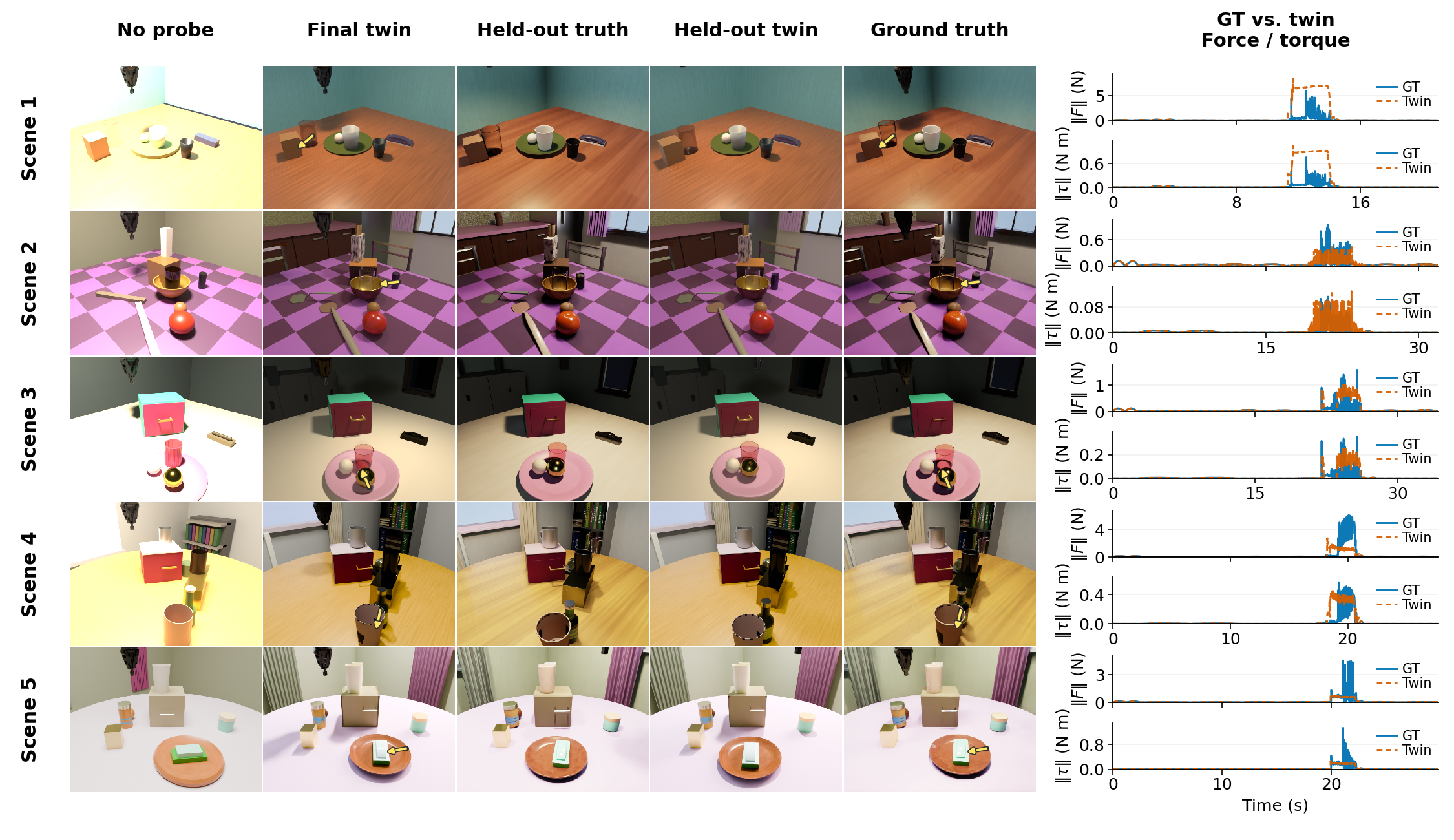}
\caption{\textbf{Visual reconstruction and held-out dynamics in 5 sim-to-sim scenes.} Rows: S1--S5. Columns: no-probe twin, final twin, source and twin after a held-out push, source scene, and wrist force/torque. Yellow arrows show the commanded push direction, not to scale. Each row shows the scene's held-out push with the lowest final position error.}
    \label{fig:3}
\end{figure*}

\begin{table}[!t]
  \centering
  \caption{Sim-to-sim results per run. Dynamics cells: \emph{final\,/\,baseline} (pre-contact twin).
    Seen: replay of the agent's own actions; held-out: unseen actions (medians over moved objects; force over actions).
  Static: predicts no motion.
    Canon: fixed camera, initial scene; unused: captured views held out of fitting.
    Lights: GT lights with a twin light within 10\,cm; pendant: error for the light above the table.
  }
  \label{tab:eval}
  \footnotesize
  \setlength{\tabcolsep}{3pt}
  \begin{tabular}{lccccc}
  \toprule
   & S1 & S2 & S3 & S4 & S5 \\
  \midrule
  Scene difficulty     & 0.37 & 0.83 & 0.50 & 0.56 & 0.50 \\
  Objects recovered    & 7/7  & 9/10 & 6/7  & 8/8  & 9/9  \\
  Chamfer [mm]         & 3.7  & 4.1  & 2.6  & 5.5  & 4.7  \\
  Mass err.\ [\%]      & 12.9 & 3.0  & 3.1  & 2.5  & 0.5  \\
  \midrule
  \multicolumn{6}{l}{\emph{Dynamics, seen}} \\
  Pos.\ [mm]           & 3/7  & 23/79 & 4/25 & 2/22 & 5/25 \\
  \midrule
  \multicolumn{6}{l}{\emph{Dynamics, held-out}} \\
  Pos.\ [mm]           & 20/19   & 12/52   & 12/21   & 13/19   & 7/23    \\
  Pos., static [mm]    & 41      & 45      & 44      & 42      & 48      \\
  Rot.\ [$^\circ$]     & 8/10    & 6/17    & 29/12   & 12/12   & 4/10    \\
  Force [N]            & 3.9/2.6 & 4.0/4.5 & 2.6/3.0 & 3.0/2.7 & 5.2/5.1 \\
  Status [\%]          & 76/88   & 96/93   & 86/90   & 80/75   & 89/89   \\
  \midrule
  \multicolumn{6}{l}{\emph{Appearance}} \\
  PSNR, canon.\ [dB]   & 22.9 & 18.2 & 24.0 & 21.1 & 18.6 \\
  PSNR, unused [dB]    & 21.8 & 16.3 & 23.0 & 20.1 & 17.5/16.9 \\
  SSIM, canon.         & 0.79 & 0.64 & 0.84 & 0.68 & 0.72 \\
  SSIM, unused         & 0.73 & 0.51 & 0.80 & 0.71 & 0.70/0.66 \\
  MAE, canon.\ [/255]  & 12   & 20   & 11   & 13   & 18   \\
  MAE, unused [/255]   & 13   & 31   & 11   & 14   & 20/20 \\
  Lights $<$10\,cm     & 1/4  & 0/4  & 1/2  & 2/3  & 3/5  \\
  Pendant err.\ [cm]   & 2.0  & 12.6 & 0.3  & 2.1  & 114  \\
  \bottomrule
  \end{tabular}
\end{table}

Across five hidden scenes of 7--10 objects, each with a budget of 24 contact actions, 60 free moves, 400 observations and up to 6 resets, interaction made the agent's twins more faithful in geometry, mass, appearance and held-out object motion, but not in friction or contact forces (Fig.~\ref{fig:3}, Table~\ref{tab:eval}). What the agent recovered depended on what it chose to probe: properties it measured directly were accurate, properties it never probed stayed at vision-based priors, and it sometimes left an object untouched altogether, a behavior we will investigate in the full paper. It used all 24 contacts but at most a third of its free moves and a quarter of its observations.

Geometry was recovered reliably with 39 of 41 objects found and median Chamfer distances of 2.6--5.5\,mm. Masses the agent weighed by lifting were within 0.5--12.9\% of the truth, with the truth inside the agent's interval in 22 of 23 cases, whereas unweighed masses stayed at priors (33--144\% error). Overall, mass error fell from 74\% to 32\%. 
Friction, by contrast, was not identified even where the agent tried. The agent ran dedicated probes, mostly pushes, on a few objects and fitted friction to the motion they produced, but all six coefficients it inferred this way were off by 30--83\% and only one interval contained the truth. The agent declared a parameter unidentified only once. Over each run, friction error rose in four of five runs (median 21\% to 32\%) as the agent fitted it to observed motion.
Appearance improved in the same way: the no-probe twins placed objects roughly correctly but got lighting, materials and colors wrong. The final twins corrected most of these (Table~\ref{tab:eval}). In every run, the agent also fitted appearance to wrist-camera views, for example using the wrist camera to find light positions. On views it captured but held out of fitting, PSNR was 1.0--1.9,dB lower in every run, and SSIM and MAE were mostly worse. Against the ground-truth lights, the agent placed 7 of 18 within 10\,cm, including the pendant above the table within 0.3--2.1\,cm in three scenes, but missed others entirely and modeled no sun in the three scenes that had one.
These parameter errors carry over to held-out dynamics. On the agent's own replayed actions, the final twins' median position error was 2.3--5.0\,mm (22.8\,mm in S2), but on 121 held-out actions it was 7.0--20.2\,mm, higher than on replay in four of five runs, so replay alone overstates fidelity.
The final twins still clearly beat a static twin (40.7--47.6,mm) in every run and the no-interaction baseline in four of five (e.g.\ 11.7 vs.\ 52.0,mm in S2; in S1 the two were similar, 20 vs.\ 19,mm), and execution status matched in 76--96\% of actions. Rotation error and force RMSE, however, did not improve consistently over the baseline, and the worst push per scene was off by 58--336\,mm. Articulated objects followed the same pattern---the agent actuated the cabinet in every run that had one, recovering the S3 drawer's axis within 0.23$^\circ$ and predicting its held-out pull within 0.4\,mm, but door ranges were 5--11$^\circ$ short and both lid hinges were missed. 
Finally, in a prompt ablation on one further scene, an extended prompt with a menu of techniques gave lower center and mass errors (4.0 mm, 20.7\%) than the original (4.6 mm, 37.8\%) and minimal (10.5 mm, 68.2\%) prompts; with one run each, this is descriptive.

\subsection{Real to Sim Results}

\begin{figure}[t]
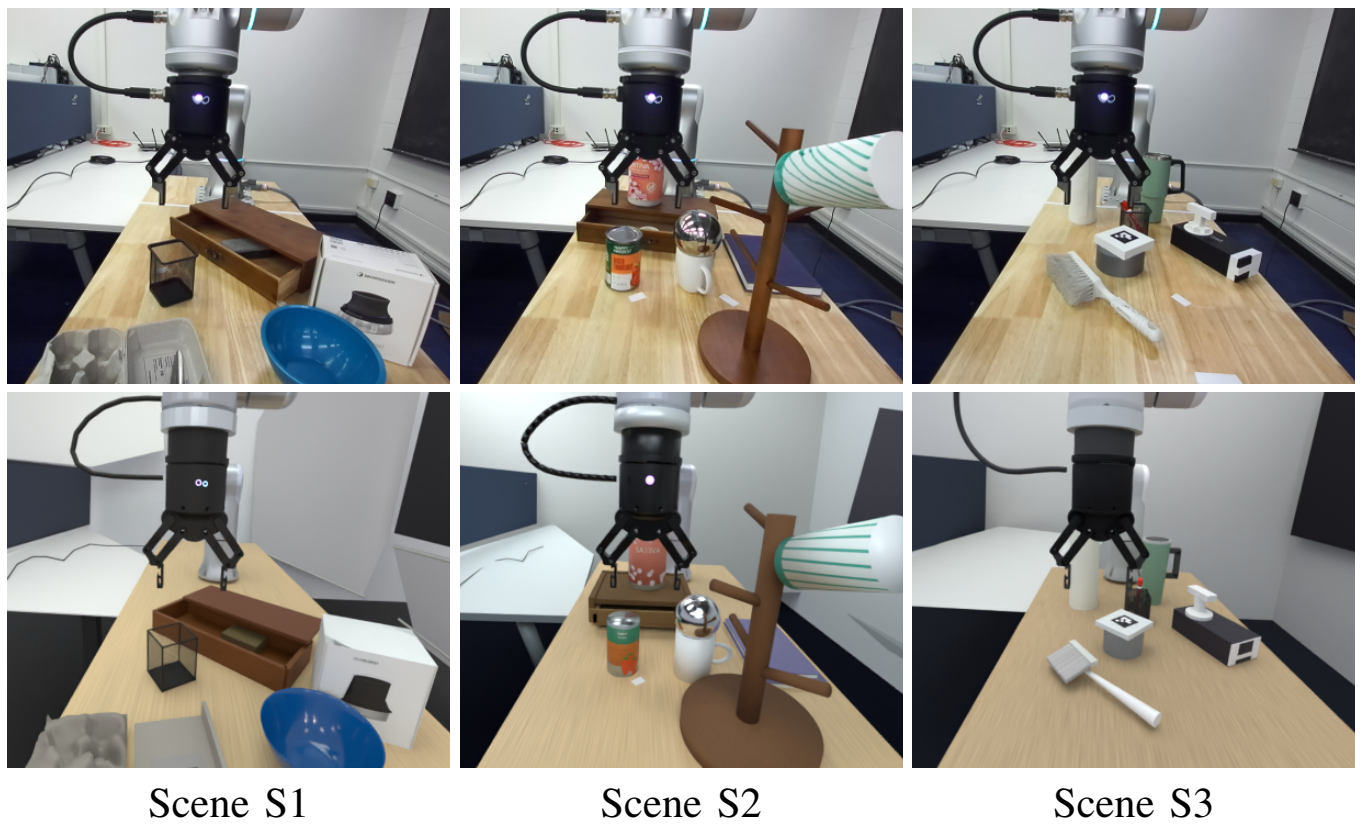

    \centering
    \setlength{\tabcolsep}{1pt}
    \renewcommand{\arraystretch}{0.5}
    \newcommand{\rimg}[1]{\adjustimage{trim={{0.23\width} 0 {0.14\width} {0.05\height}},clip,width=0.33\linewidth}{image/#1}}
    \begin{tabular}{@{}ccc@{}}
        \rimg{r2s_S1_real.png} & \rimg{r2s_S2_real.png} & \rimg{r2s_S3_real.png} \\
        \rimg{r2s_S1_twin.png} & \rimg{r2s_S2_twin.png} & \rimg{r2s_S3_twin.png} \\[2pt]
        \footnotesize Scene S1 & \footnotesize Scene S2 & \footnotesize Scene S3 \\
    \end{tabular}
    \caption{\textbf{Real-to-sim scenes.} Top: real canonical camera image. Bottom: the agent's frozen
    twin rendered from the same calibrated camera.}
    \label{fig:4}
\end{figure}


We ran the agent on three real tabletop scenes with 6, 8 and 7 measured objects (Fig.~\ref{fig:4}), each for four hours with a budget of 20 contact actions, 20 free moves and no resets (Table~\ref{tab:r2s_summary}). As with sim-to-sim, interaction improved appearance and the few masses the agent measured, but the twins ailed to predict held-out motion, and each scene failed for a different reason.
\newline \indent The agent weighed 5 of 21 objects: four by suspended grasps, within 3.5\%, and a box from two pushes, 23.2\% off. The other 16, mostly stacked, contained or hard to grasp, stayed at priors (median error 56\%, up to 1624\% for a chalk eraser), and most of these priors were too heavy. Geometry was accurate where the camera could see, with visible surfaces 2--5\,mm from the observed point cloud, but across 51 measured dimensions, the median error was 9.4\%. These large errors were driven by extents the camera never saw and from scene structure, such as a drawer box modeled as two loose parts. Appearance was worse than in simulation on all three metrics, although the MAE was 45--80\% lower than the no-interaction baseline.
\newline \indent Dynamics did not substantially improve with interaction. In scene~2, the fitted parameters gave the same push endpoint error as the priors, and in all scenes most held-out displacements differed from the real ones beyond the noise floor. In scene~1, execution status matched for all 29 actions, but long slides were under-predicted. The wire pen holder moved 78--94\,mm in reality versus 20--23\,mm in the twin, with a sustained 35\,N at the wrist versus 0.4\,N. In scene~2, the can slid 41\,mm in the twin versus 30\,mm in reality, although its mass had been measured. In scene~3, the twin started pushes at the contact point rather than 3\,cm before it, as the real controller does, so 8 of 12 pushes ended in simulated protective stops.
Unlike in simulation, the agent never actuated a joint on real hardware. In scene~1, it modeled the drawer box as two loose bodies and the egg carton as rigid despite recognizing its hinge. In scene~2, it tested the drawer's rail with two inward touches that did not move it, then stopped after two protective stops and left the joint unidentified.

\begin{table}[t]
\centering
\small
\caption{Real-to-sim results per scene. Mass errors are median $|\hat m - m|/m$.
Held-out error is the median vector error of the target object's displacement;
noise floor is the spread of repeated real actions or resets.}
\label{tab:r2s_summary}
\resizebox{\columnwidth}{!}{
\begin{tabular}{lccc}
\toprule
 & Scene 1 & Scene 2 & Scene 3 \\
\midrule
Objects (GT) & 6 & 8 & 7 \\
Masses identified / error & 2 / 12.7\% & 2 / 2.7\% & 1 / 3.4\% \\
Masses assumed / error & 4 / 114\% & 6 / 62\% & 6 / 40\% \\
Dimensions: median error ($\le$10\%) & 10.5\% (50\%) & 9.3\% (59\%) & 10.3\% (44\%) \\
Visible-surface distance [mm] & 4.8 & 2.1 & 3.9 \\
Canonical RGB MAE [/255] & 23.2 & 29.9 & 21.0 \\
Canonical PSNR [dB] & 16.2  & 14.5  & 16.7  \\
Canonical SSIM      & 0.597 & 0.581 & 0.639 \\
Held-out executions & 29 & 13 & 19 \\
Held-out error [mm] & 14.0 & 17.4 & 20.0 \\
Noise floor [mm] & 0.4--21.9 & 1.3 & 0.8--9.2 \\
Within $2\times$ noise & 32\% & 0\% & 17\% \\
\bottomrule
\end{tabular}
}
\end{table}

\subsection{Agent Strategy}
Of the engines the prompt allowed, the agent chose PhysX in every simulated run and MuJoCo in every real run after explicit tests, rendering with Blender Cycles throughout. It tested differentiable simulation (MJX) in every run but never used it for full-scene contact fitting. Actions were almost never selected by a program (0 of 240 decisions in simulation, 2 of 68 on the real robot). The agent planned and executed each probe and on its own, often ordering probes for identifiability, such as weighing an object before pushing it. Its scripts fitted geometry and appearance to images and mass to static lifts, while friction, fitted to replays of pushes, stayed poorly constrained because it enters push resistance only through its product with mass. Unprobed quantities kept the agent's priors.

\section{Preliminary Conclusion and Future Work} 
\label{sec:conclusion}

Our preliminary results partially support our hypothesis: without any explicit information-gain evaluation, the agent planned and executed its own probing, and the resulting twins were more accurate than the no-interaction baseline in geometry, mass, appearance and, in simulation, held-out motion. However, contact forces did not improve, friction estimates got worse in simulation, and on real hardware the twins failed to predict held-out motion.

 Three insights follow. First, the agent was much better at building the visual side of the twin than the physical side: geometry and appearance improved with interaction, but friction, contact forces and held-out motion did not improve. This may reflect the agent's training, which likely includes far more 3D modeling and rendering work in tools such as Blender than estimating physics from contact. Second, the agent's choice of what to probe mattered more than how precisely it measured---weighed masses were accurate, but most objects were never weighed. Third, fitting a twin to its own observations is not the same as recreating the scene. Fitted friction was incorrect while still reproducing observed motion, so evaluation on held-out actions is essential.

\subsection{Future work}

The preliminary results leave several questions open, which we will address in the full paper:
\begin{itemize}[leftmargin=*]
    \item \textbf{Are the agent's interactions more informative than uninformed ones?} We have not yet compared the agent's probes with random or scripted probes at the same budget, so we cannot attribute the gains to the agent's choices. We will add this same-budget baseline and run 15 sim-to-sim and 15 real-to-sim trials to report effects with confidence intervals rather than per-run ranges.
    \item \textbf{Why does the agent leave parameters unprobed?} Most masses and frictions stayed at priors, and some objects were never touched. We will further analyze the agent's logged beliefs to see why it skipped these parameters, and vary the contact budget and time limit, including a few runs without limits, to separate budget constraints from the agent's own choices.
    \item \textbf{Can a better harness improve the agent's handling of physical contact?} The agent ran without any harness, and its physics estimates were its weakest results. We will test whether contact-specific support, such as a model of the robot controller, routines for estimating friction and contact, and a wider range of actions, improves what the agent infers from contact and the twin's held-out dynamics. 
    \item \textbf{Does appearance generalize beyond the fitted views?} Appearance was worse on captured views held out of fitting, and real-to-sim is evaluated on a single camera that the agent also sees. We will add an evaluator-only camera in both settings.
    \item \textbf{Which design choices matter?} The extended prompt outperformed the others in a single scene. We will repeat the prompt ablation across scenes and compare other frontier agents and tool access.
  \end{itemize}


\newpage
\bibliographystyle{plainnat}
\bibliography{references}

\end{document}